\documentclass[conference]{IEEEtran}  
\IEEEoverridecommandlockouts
\usepackage{cite}
\usepackage{multirow}
\usepackage{booktabs}
\usepackage{tabularx}
\usepackage{amsmath,amssymb,amsfonts}
\usepackage{algorithmic}
\usepackage{graphicx}
\usepackage{caption}
\usepackage{subcaption} 
\usepackage{textcomp}
\usepackage{xcolor}
\def\BibTeX{{\rm B\kern-.05em{\sc i\kern-.025em b}\kern-.08em
    T\kern-.1667em\lower.7ex\hbox{E}\kern-.125emX}}
\makeatletter
\newcommand{\linebreakand}{%
  \end{@IEEEauthorhalign}
  \hfill\mbox{}\par
  \mbox{}\hfill\begin{@IEEEauthorhalign}
}
\makeatother
\begin{document}

\title{ Uncertainty-Aware Deep Kernel Gaussian Process Estimation for Proximal Policy Optimisation Control in Mixed Autonomy Traffic Systems \\
\thanks{
The authors thank the Indonesia Endowment Fund for Education (LPDP) for the funding support during the PhD research of Esa Apriaskar with contract no. 20230722299644 and to the government of Thailand for the scholarship of A. Horprasert.

}

\thanks{

\copyright~2026 IEEE. Personal use of this material
is permitted. Permission from IEEE must be obtained
for all other uses, in any current or future media,
including reprinting/republishing this material for
advertising or promotional purposes, creating new
collective works, for resale or redistribution to
servers or lists, or reuse of any copyrighted
component of this work in other works.

\par\smallskip
This is the author-accepted manuscript of
E. Apriaskar, X. Liu, A. Horprasert, and
L. Mihaylova, ``Uncertainty-Aware Deep Kernel
Gaussian Process Estimation for Proximal Policy
Optimisation Control in Mixed Autonomy Traffic
Systems,'' in 2026 IEEE International Conference
on Multisensor Fusion and Integration for
Intelligent Systems (MFI), Pilsen, Czech Republic,
2026, pp. 1--6.

DOI: https://doi.org/10.1109/MFI71415.2026.11787729.
}
}

\author{
\IEEEauthorblockN{1\textsuperscript{st} Esa Apriaskar\IEEEauthorrefmark{1}}%
  \IEEEauthorblockA{\textit{School of Electrical and Electronic Engineering} \\
  \textit{University of Sheffield}, United Kingdom}  \IEEEauthorblockA{\textit{Department of Electrical Engineering} \\
  \textit{Universitas Negeri Semarang}, Indonesia \\
  eapriaskar1@sheffield.ac.uk \\
  }
  \and
  \IEEEauthorblockN{2\textsuperscript{nd} Xingyu Liu}
  \IEEEauthorblockA{\textit{School of Electrical and Electronic Engineering} \\
  \textit{University of Sheffield},\\ United Kingdom \\
  xliu231@sheffield.ac.uk
  }
  \linebreakand
  \IEEEauthorblockN{3\textsuperscript{rd} Amornyos Horprasert}
  \IEEEauthorblockA{\textit{School of Electrical and Electronic Engineering} \\
  \textit{University of Sheffield}, United Kingdom \\
  ahorprasert1@sheffield.ac.uk
  }
  \and
  \IEEEauthorblockN{4\textsuperscript{th} Lyudmila Mihaylova}
  \IEEEauthorblockA{\textit{School of Electrical and Electronic Engineering} \\
  \textit{University of Sheffield}, United Kingdom \\
  l.s.mihaylova@sheffield.ac.uk
  } 
}

\maketitle

\begin{abstract}
Autonomous vehicle (AV) control with reinforcement learning (RL) policy generation has been an active area of research. However, most state-of-the-art methods assume that data is available and sufficient for training, whereas in a practical traffic system, some data may be missing due to sensor failures or communication losses. This paper presents a probabilistic prediction approach leveraging deep kernel learning (DKL) to handle uncertainties arising from missing data during RL policy learning. The prediction result is induced into the policy learning of a proximal policy optimisation (PPO). DKL uses data from the initial episodes of policy learning to train a probabilistic prior before using it for the rest of the policy learning. The proposed framework is evaluated through simulations on a single-lane ring road in a mixed-autonomy environment. The results show that the approach retained approximately 98\% of the cumulative reward achieved under the 'No Missing' condition. It also outperforms the PPO with standard Gaussian processes (GPs) as its prediction method and linear extrapolation for handling the missing data.

\end{abstract}


\section{Introduction}
Traffic efficiency has become an important issue worldwide. Traditional approaches, such as speed limiting, dynamic routing, and signal timing, were explored~\cite{luo_real-time_2016, toulouse_speed_2020, jin_group-based_2017}. However, resilient solutions are needed for allowing Autonomous Vehicles (AVs) in traffic systems. AVs deployment in traffic systems is essential for optimising the traffic flow and reducing congestion, especially in mixed traffic with human-driven vehicles (HDVs)~\cite{yan_unified_2023}. To tackle that problem, some studies adopt Proximal Policy Optimisation (PPO) for control policy learning, which aligns with the nature of mixed-autonomy traffic~\cite{quang_tran_proximal_2020, liu_deep_2024}.
 
In PPO, an agent requires informative observations to determine its action policy~\cite{schulman_proximal_2017}. However, in real-world traffic systems, data from surrounding vehicles can be lost due to sensor failures or communication disruptions~\cite{offor_traffic_2019, bakibillah_robust_2022}. This situation can degrade the quality of the agent's decisions or even influence the safety because of the information uncertainty~\cite{zaker_rare_2024}. A common approach is to estimate the missing data before feeding it into the policy~\cite{sun_traffic_2022}, although many methods merely produce estimated values without accounting for the associated level of uncertainty~\cite{zhu_robust_2026, huang_vehicle-following_2022}. In reinforcement learning, this is critical because uncertain estimates can mislead the policy and result in suboptimal action selection.

To address this issue, this study introduces an uncertainty-aware prediction framework for handling missing data in a PPO-based mixed-autonomy traffic control setting using deep kernel learning (DKL). More specifically, it considers intermittent missing data of the preceding HDV’s speed, which is required by the AV agent but unavailable and introduced as consecutive bursts with fixed horizons. While Gaussian Processes (GPs)~\cite{rasmussen_gaussian_2006} can be an option to tackle this challenge because they can probabilistically predict the underlying functions of the data and provide uncertainty quantification, DKL offers more expressive estimation to better handle uncertainty~\cite{wilson_deep_2016}. By predicting the missing data and leveraging uncertainty characterisation with the kernel layer, the proposed PPO operates in an  uncertainty-aware manner.

This work has three main contributions: 1) we propose a probabilistic estimation based on DKL as a prediction framework to reconstruct missing data in PPO-based mixed-autonomy traffic control, 
2) we characterise the uncertainty and induce it into the prediction process to allow for the reliability of the values used during policy learning,  
3) we evaluate the proposed framework under intermittent burst missing-observation conditions and compare its performance to the standard PPO and when GP or linear extrapolation is used for the prediction of the missing data.

The rest of the paper is organised as follows. Section~\ref{sec{:elated_work}} present the related state-of-the-art approaches, Section \ref{sec:proposed_methods} describes the proposed methods, Section \ref{sec:results} gives results and their evaluation. Finally, Section \ref{sec:conclusions} summarises the conclusions.

\section{Related Works}\label{sec{:elated_work}}
\subsection{PPO-based Control for Mixed Autonomy Traffic}
In the context of mixed-autonomy traffic, some studies have suggested that deep reinforcement learning-based control, including PPO, can improve traffic efficiency metrics, such as network-average velocity, reduce stop-and-go waves, and even optimise energy/fuel consumption~\cite{wei_mixed-autonomy_2019, liu_deep_2024}. Although some studies have widely adopted PPO for solving this control problem, it is a widely held view that many standard PPO implementations use the current state or observation vector to generate policies and assume that the observation available at each timestep provides sufficient information for decision-making~\cite{schulman_proximal_2017}. For instance, Wei et al.~\cite{wei_mixed-autonomy_2019} and Peng et al.~\cite{peng_connected_2021} assume that the AV speed and other vehicle information are available through V2V (Vehicle-to-Vehicle) or V2I (Vehicle-to-Infrastructure) technologies. In the same vein, Tran and Bae~\cite{quang_tran_proximal_2020} explicitly mention that this information is provided through SUMO (Simulation of Urban MObility)~\cite{lopez_microscopic_2018}.

\subsection{Missing Data in Observations of Mixed Autonomy Traffic}

In practice, a fully observable state or complete observation is not always possible due to sensor or communication failures, leading to some missing observations. Some studies, such as~\cite{liu_deep_2024,yan_unified_2023, liu_multi-agent_2024} have recognised the possibility of partial state observation and have defined a partially observable Markov decision process (POMDP) to account for uncertainty in mixed-autonomy traffic. Yet, only a limited number of studies, such as~\cite{cai_multi-agent_2024}, discuss a more practical issue: missing data or information in some observations, which in this case is due to communication losses. In a similar spirit to addressing missing information, Vogt-Lowell et al.~\cite{vogt-lowell_when_2026} introduce temporal sequence models to make PPO more robust to sensor drift. However, this approach has not yet been employed in mixed-autonomy traffic systems, while it is essential to handle this issue since sensor or communication failure is a highly likely case in a real mixed-autonomy traffic environment and a critical component that can lead to good decision-making. 

\section{Proposed Methods}\label{sec:proposed_methods}
\subsection{Problem Formulation}
\begin{figure}[ht!]
  \centering
  \includegraphics[width=0.7\linewidth]{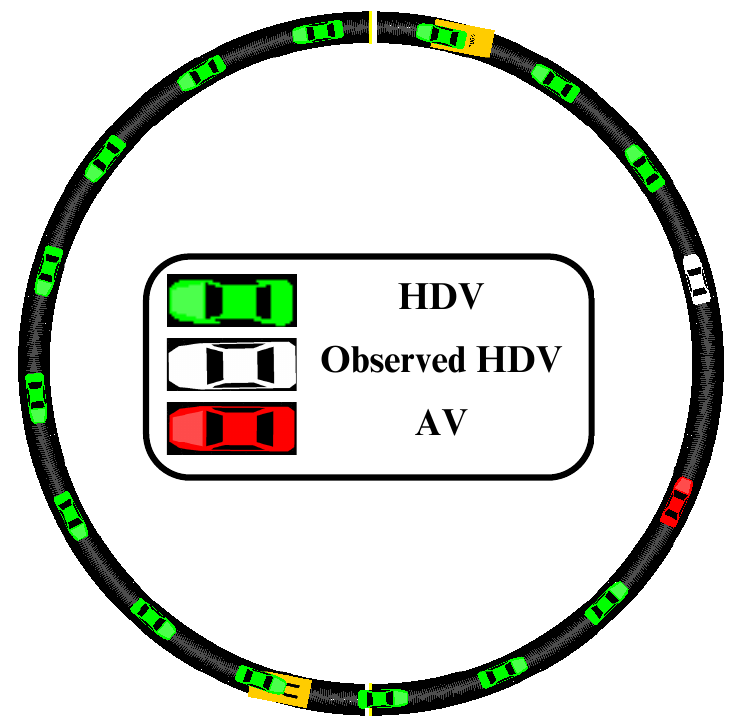}
  \caption{Single-lane Ring Road Environment.}
  \label{fig:fig3-1}
\end{figure}

We consider longitudinal control of an AV in a single-lane ring-road traffic scenario simulated in SUMO and interfaced through TraCI~\cite{wegener_traci_2008}. The single-lane circular road has a circumference of C = 200 metres, comprising $N = 16$ vehicles as illustrated in Fig.~\ref{fig:fig3-1}. The AV, highlighted in red, and the HDVs, shown in white and green, continuously circulate along the track.

The car-following control problem is generally formulated as a Markov Decision Process (MDP), 
defined by the tuple 
$\langle \mathcal{S}, \mathcal{A}, \mathcal{P}, \mathcal{R}, \gamma \rangle$, 
where $\mathcal{S}$ denotes the state space, $\mathcal{A}$ the action space, 
$\mathcal{P}(\mathbf{s}_{t+1}|\mathbf{s}_t,a_t)$ the transition probability distribution 
$r(\mathbf{s}_t, a_t)$ the reward function, 
and $\gamma \in (0,1)$ the discount factor. 
Although the environment state $\mathbf{s}_t$ in this experiment contains the kinematic information of all vehicles in the ring, the control policy does not have direct access to the full state. Instead, the controller receives it through the $\mathbf{o}_t = f_o(\mathbf{s}_t)$.
The control action \(a_t\) is then selected according to the observation-based policy $\pi(a_t | \mathbf{o}_t)$,
rather than a full-state policy $\pi(a_t | \mathbf{s}_t)$. Therefore, the execution of policy learning relies solely on the available observations $\mathbf{o}_t$. This reflects a practical scenario in which the controller has access to only a portion of the complete kinematic information of the traffic system.

The transition dynamics $\mathcal{P}$ is implicitly defined by the traffic simulator SUMO. At each discrete time step $t$ with step size $\Delta_t=0.5s$, AV acting as the agent observes a 3-dimensional state vector
\begin{equation}
    \mathbf{o}_t = [v_t^{AV},\, v_t^{L},\, d_t], 
    \label{eq1}
\end{equation}
where $v_t^{AV}$ is the AV speed, $v_t^{L}$ is the leading vehicle (observed HDV) speed, and $d_t$ is the longitudinal gap to the leading vehicle. The agent outputs a continuous acceleration action $a_t$ as a signal control applied in the traffic environment for duration $\Delta_t$. Control episodes consist of an initial warm-up period $T_{init}=500s$ followed by a fixed horizon $T=1000s$. During the warm-up period, all vehicle maximum speeds are temporarily constant until all vehicles are present in the ring. The initial control state is captured at the end of the warm-up horizon. The base environment reward for the control is the instantaneous AV speed, $r(\mathbf{s}_t,a_t) = v^{AV}_t$, which encourages traffic efficiency by producing higher speeds.
The objective is to learn a policy 
$\boldsymbol{\pi}_\theta(a_t|\mathbf{o}_t)$ 
that maximises the expected discounted return
\begin{equation}
\mathbb{E}_{\mathbf{s}_0\sim d_0(\mathbf{s}_0),a_t\sim\boldsymbol{\pi}({a_t|\mathbf{s}_t}),\mathbf{s}_{t+1}\sim \mathcal{P}(\mathbf{s}_{t+1}|\mathbf{s}_t,a_t)} \left[ \sum_{t=0}^{T-1} \gamma^t r(\mathbf{s}_t,a_t) \right].
\end{equation}
We introduce missing data in $v_t^{L}$ so that the agent does not always observe the true
observations $\mathbf{o}_t$,
but instead operates on a corrupted observation 
$\tilde{\mathbf{o}}_t$.

\subsection{Proximal Policy Optimization for Continuous Control}
We train the policy using Proximal Policy Optimisation (PPO)~\cite{schulman_proximal_2017} with an actor-critic deep reinforcement learning framework. The actor parameterises a Gaussian policy 
$\boldsymbol{\pi}_\theta(a_t|\mathbf{o}_t)$
over the continuous action space, while the critic estimates the state value function 
$V_{\phi}(\mathbf{o}_t)$.

The state-value estimate $V_\phi(\mathbf{o}_t)$ is computed by a 
separate critic multilayer perceptron (MLP) that takes the three-dimensional observation $\mathbf{o}_t$ as mentioned in~\ref{eq1} as input. The critic consists 
of two hidden layers with 64 units and Tanh activation functions, 
followed by a linear scalar output layer:
\begin{equation}
V_\phi(\mathbf{o}_t)
=
W_3^{V}
\sigma\!\left(
W_2^{V}
\sigma\!\left(
W_1^{V}\mathbf{o}_t+b_1^{V}
\right)
+b_2^{V}
\right)
+b_3^{V},
\label{eq:critic_network}
\end{equation}
where
$\phi=\{W_1^{V},b_1^{V},W_2^{V},b_2^{V},W_3^{V},b_3^{V}\}$
denotes the critic parameters 
and $\sigma(\cdot)$ is the Tanh activation function.
Thus, $V_\phi(\mathbf{o}_t)\in\mathbb{R}$ is a scalar estimate of the
expected discounted return from the current observation.

\noindent \textbf{Action Sampling.}
Given 
$\mathbf{o}_t$,
an action \(a_t\) is sampled from the Gaussian policy and clipped to the permissible range $[a_{\min}, a_{\max}]$
\begin{equation}
\tilde{a}_t \sim \boldsymbol{\pi}_\theta(\cdot|\mathbf{o}_t), \quad
a_t = \mathrm{clip}(\tilde{a}_t, -2.5, 1.8).
\label{eq2}
\end{equation}
The action log-probability is computed as
\begin{equation}
\log \boldsymbol{\pi}_\theta(a_t|\mathbf{o}_t) = \sum_{i} \log p(a_{t,i})
\label{eq2A}
\end{equation}

\noindent \textbf{Advantage estimation.}
We employ Generalised Advantage Estimation (GAE)~\cite{schulman_proximal_2017} to estimate the advantage of each state-action pair. Let $\gamma$ denotes the discount factor $(\gamma=0.99)$ and $\lambda$ the GAE parameter $(\lambda=0.95)$. The temporal-difference (TD) residual is,
\begin{align}
\delta_t &= r(\mathbf{s}_t,a_t) + \gamma V_{\phi}(\mathbf{o}_{t+1}) - V_{\phi}(\mathbf{o}_t),
\label{eq3-1}
\end{align}
and the estimated advantage is
\begin{align}
\hat{A}_t &= \sum_{l=0}^{\infty} (\gamma \lambda)^l \, \delta_{t+l},
\label{eq3-2}
\end{align}
where $l$ denotes the number of steps ahead from time $t$. The critic target $V_t^{\text{target}}$ is then defined as 
\begin{equation}
V_t^{\text{target}} = \hat{A}_t + V_{\phi}(\mathbf{o}_t).
\label{eq4}
\end{equation}

\noindent \textbf{PPO Objective and Optimisation.} The probability ratio $\rho_t(\theta)$ between the current policy and the old policy is defined as
\begin{equation}
\rho_t(\theta) = 
\frac{\boldsymbol{\pi}_\theta(a_t|\mathbf{o}_t)}{\boldsymbol{\pi}_{\theta_{\text{old}}}(a_t|\mathbf{o}_t)}.
\end{equation}

The clipped surrogate objective for the actor is given by
\begin{equation}
\begin{aligned}
\mathcal{L}^{\text{actor}}(\theta) =
&\ \mathbb{E}_t \Big[
\min \big(
\rho_t(\theta) A_t,\;
\mathrm{clip}(\rho_t(\theta), 1 - \epsilon, 1 + \epsilon)\, A_t
\big)
\Big] \\
&+ \beta \, \mathbb{E}_t \big[ \mathcal{H}(\boldsymbol{\pi}_\theta(\cdot|\mathbf{o}_t)) \big],
\end{aligned}
\end{equation}
where $\epsilon$ is the clipping parameter ($\epsilon=0.2$) to help prevent excessively large policy updates, $\beta$ is the entropy coefficient, and $\mathcal{H}(\boldsymbol{\pi}_\theta(\cdot|\mathbf{o}_t))$ is the policy entropy, which $\mathcal{H}(\boldsymbol{\pi}_\theta(\cdot|\mathbf{o}_t)) =
-\mathbb{E}_{\mathbf{a}_t \sim \pi(\cdot|\mathbf{o}_t)}
[\log \pi(\mathbf{a}_t|\mathbf{o}_t)]$, defines the expected uncertainty of the policy distribution over actions given the observation.
The critic is optimised by minimizing 
the squared error between the predicted value and the target
\begin{equation}
\mathcal{L}^{\text{critic}}(\phi) =
\mathbb{E}_t \Big[
\big( V_\phi(\mathbf{o}_t) - V_t^{\text{target}} \big)^2 \Big].
\end{equation}

Optimisation is performed using Adam~\cite{kingma_adam_2015} 
with $\epsilon_{Adam}=10^{-5}$ as a small constant for numerical stability of the parameter update rule, and gradients are clipped with a maximum norm of $0.5$. Both actor and critic learning rates are linearly decayed over the course of training.

\subsection{Missing Data Mechanism}

To simulate sensor or communication failures, we remove the data of the leader velocity component in the next observation and replace it with an estimated value:
\begin{equation}
\tilde{\mathbf{o}}_{t+1} = [v^{AV}_{t+1},\; \tilde{v}^{L}_{t+1},\; d_{t+1}],
\end{equation}
where $\tilde{v}^{L}_{t+1}$ is the leading vehicle velocity used by the PPO controller and may differ from the true velocity when the measurement is missing. Missing measurements are introduced in fixed-length consecutive bursts with $H \in \{48,72,96\}$ simulation steps. With $\Delta_t=0.5s$, these correspond to burst durations of $24$, $36$, and $48 s$. For all three cases, the total number of missing lead-velocity states is kept constant at $1440$ per training episode, yielding $30$, $20$, and $15$ bursts for $H=48$, $72$, and $96$, respectively. Missingness is disabled during the first five PPO training episodes, and it is used as the training period for the probabilistic estimation.

\subsection{Prediction of the Missing Data}

To handle missing data, we employ a probabilistic approach to estimate the leader velocity conditioned on past observations. The model takes as input a sliding window of features
\begin{equation}
\mathbf{x}_t = \mathrm{vec}\big( [\mathbf{f}_{t-W+1}, \dots, \mathbf{f}_t] \big),
\end{equation}
where
\begin{equation}
\mathbf{f}_t = [a_t,\; v^{AV}_t,\; d_t,\; v^{L}_t].
\end{equation}

We adopt Deep Kernel Learning (DKL) as the primary imputation representation, which combines a neural network feature extractor with a Gaussian process (GP) to enable both expressive representation learning and uncertainty estimation.

Given the input window, $\mathbf{x}_t \in \mathbb{R}^{W \times F}$ where $W$ denotes the window size and $F$ is the number of features per time step, the features are first vectorised and passed through a neural network $E_{\psi}(\cdot)$
\begin{equation}
\mathbf{z}_t = E_{\psi}(\mathbf{x}_t),
\end{equation}
where $\mathbf{z}_t \in \mathbb{R}^{d}$ is a low-dimensional latent representation 
with $d=8$.
The feature extractor $E_{\psi}(\cdot)$ is implemented as a multi-layer perceptron (MLP) 
with the following architecture:
\begin{equation}
E_{\psi}(\mathbf{x}_t) = W_3 \, \sigma \big( 
W_2 \, \sigma \big( 
W_1 \, \mathrm{LN}(\mathbf{x}_t) + b_1 
\big) + b_2 
\big) + b_3,
\end{equation}
where $W_3, W_2,$ and $W_1$ define the weight matrices from the three fully-connected layers in the MLP, $\mathrm{LN}(\cdot)$ denotes layer normalisation, and $\sigma(\cdot)$ is the Tanh activation function. The MLP consists of three fully connected layers with sizes of $256$, $128$, and $8$, mapping the input to a latent representation.

The latent representation is then scaled to a bounded domain
\begin{equation}
\tilde{\mathbf{z}}_t = \mathcal{S}(\mathbf{z}_t),
\end{equation}
where $\mathcal{S}(\cdot)$ maps the latent representation to a bounded domain $[-1,1]^d$, and used as input to the GP with a Mat\'ern-$1/2$ kernel,
\begin{equation}
k(\tilde{\mathbf{z}}, \tilde{\mathbf{z}}') 
= \sigma_f^2 \exp\left(
- \sqrt{ (\tilde{\mathbf{z}} - \tilde{\mathbf{z}}')^\top \Lambda^{-1} (\tilde{\mathbf{z}} - \tilde{\mathbf{z}}') }
\right),
\end{equation}
where $\sigma_f^2$ denotes the kernel output scale and
$\Lambda=\mathrm{diag}(\ell_1^2,\ldots,\ell_d^2)$ is the automatic relevance determination (ARD) length-scale matrix, with $\ell_j$ representing the length scale of the $j$-th latent dimension.
The GP defines the output as a predictive distribution over the velocity of the next leader, 
\begin{equation}
p(y|\tilde{\mathbf{z}}_t) = \mathcal{N}(\mu_t, \sigma_t^2), \quad
y=v^{L}_{t+1}
\end{equation}
where $\mu_t$ and $\sigma_t$ denote the predictive mean and standard deviation, respectively.
The entire DKL model is trained end-to-end using the Adam optimiser by maximising the exact marginal log likelihood (MLL)
\begin{equation}
\begin{aligned}
\mathcal{L}_{\text{MLL}} 
&= - \log p(y|\tilde{\mathbf{z}}) \\
&= \frac{1}{2} y^\top K^{-1} y
+ \frac{1}{2} \log |K|
+ \frac{N}{2} \log(2\pi),
\end{aligned}
\end{equation}
where $K = k(\tilde{\mathbf{z}}, \tilde{\mathbf{z}}') + \sigma_n^2 \mathbf{I}$, with $\sigma_n^2$ is noise variance and $\mathbf{I}$ is an identity matrix. 

\subsection{Uncertainty-gated selection decision}  
When the data for the leading speed vehicle is missing, then this missing data is replaced based on the following logic:
\begin{equation}
\hat{v}^{L}_{t+1} =
\begin{cases}
\mu_t, & \text{if } \sigma_t \le \sigma_{\text{thr}}, \\
\tilde{v}, \;\; \tilde{v} \sim \mathcal{N}(\mu_t, \sigma_t^2), & \text{otherwise}
\end{cases}
\end{equation}
where $\mu_t$ is the predicted mean from the GP or the DKL algorithms,  $\sigma_t^2$ is the corresponding variance, and  $\sigma_{\text{thr}}$ is the decision threshold derived from the $95^{\text{th}}$ percentile of training uncertainty. This gating mechanism is meant to choose the predicted mean under low uncertainty and activate  stochastic particle-based inference (with $10$ particles sampled and aggregated) when predictive uncertainty exceeds the threshold.

\section{Results and Discussions}\label{sec:results}
This section evaluates the effectiveness of the proposed uncertainty-aware framework in handling missing data in a PPO control setting. We adopt a standard GP-based prediction as a comparison, which provides uncertainty quantification to perform the probabilistic prediction of the missing data. 

\subsection{Probabilistic Estimation Evaluation}
To ensure a fair comparison, both GP and DKL estimators are trained on the same training data collected from the first five episodes ($N_{f}=5$) during the PPO training, using the same windowing strategy and Mat\'ern kernel setting. After the first five episodes of PPO, GP and DKL training were conducted before continuing with the PPO training. Using the same device, the DKL training takes 8,738.71 seconds, while GP training takes 10,291.24 seconds. The latter takes longer time than the former due to the calculation of big matrices involved in the GP as a consequence from the size of the input window $\mathbf{x}_t$. 

\begin{figure*}[htb!]
    \begin{subfigure}[b]{0.5\textwidth} 
        \centering
        \includegraphics[height=3.9cm]{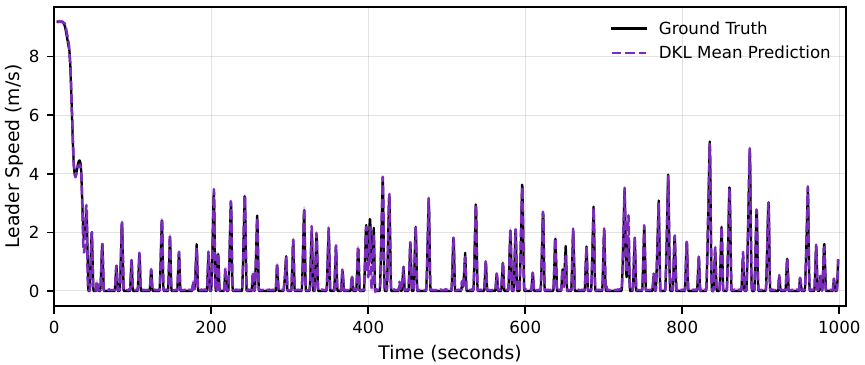}
        \caption{}
        \label{fig:fig4-1a}
    \end{subfigure}%
    ~ 
    \begin{subfigure}[b]{0.45\textwidth} 
        \centering
        \includegraphics[height=3.9cm]{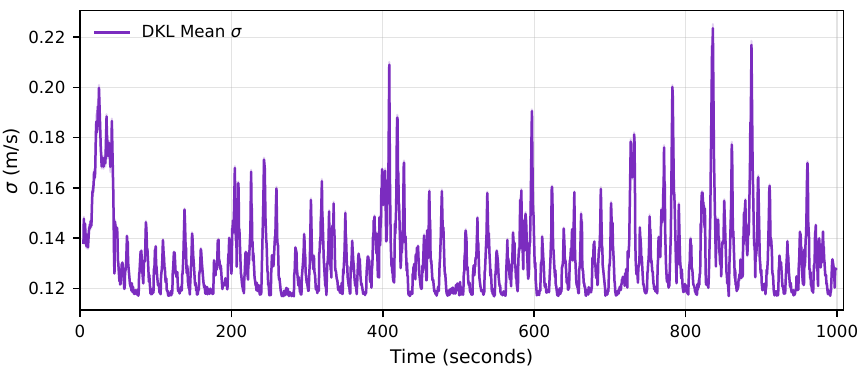}
        \caption{}
        \label{fig:fig4-1b}
    \end{subfigure}
    \caption{(a) DKL prediction with data from episode 7 of the PPO (50 Monte Carlo runs). (b) Corresponding predicted standard deviation obtained from DKL.}
\end{figure*}

\begin{figure*}[htb!]
    \begin{subfigure}[b]{0.5\textwidth} 
        \centering
        \includegraphics[height=3.9cm]{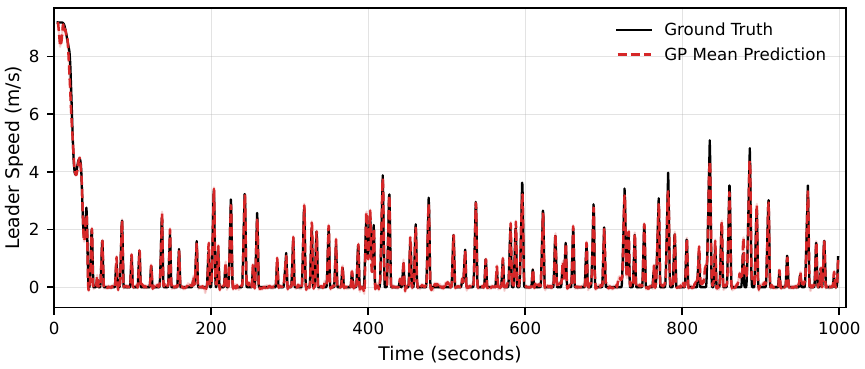}
        \caption{}
        \label{fig:fig4-2a}
    \end{subfigure}%
    ~ 
    \begin{subfigure}[b]{0.45\textwidth} 
        \centering
        \includegraphics[height=3.9cm]{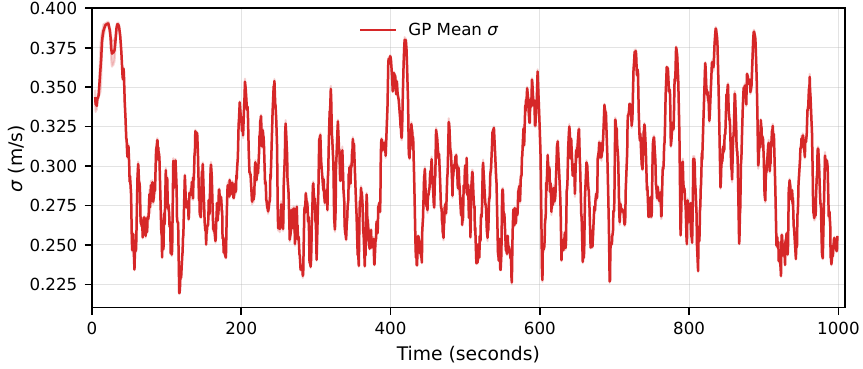}
        \caption{}
        \label{fig:fig4-2b}
    \end{subfigure}
    \caption{(a) GP prediction with data from episode 7 of the PPO (50 Monte Carlo runs). (b) Corresponding predicted standard deviation obtained from GP.}
\end{figure*}

Then we conduct the RMSE test with different data from the training data, obtained from the following episodes from episode 6-10. Fig.~\ref{fig:fig4-1a} and~\ref{fig:fig4-2a} show one of the RMSE test results by DKL and GP, respectively, compared to the ground truth within the seventh episode. It can be seen that both predictions can follow the ground truth with a convincing RMSE, although DKL has a smaller value, less than 0.1 m/s, and GP has slightly more. Table~\ref{tab1} summarises the complete RMSE test of those five episodes with 50 Monte Carlo runs, which shows that DKL performs better than GP in terms of the RMSE test. Another interesting part here is the predicted standard deviation for both methods as depicted in Fig.~\ref{fig:fig4-1b} and~\ref{fig:fig4-2b}, where DKL has a lower value than GP over time, confirming that DKL is more confident than GP in its predicted value~\cite{apriaskar_probabilistic_2024}.

\begin{table}[htbp]
\caption{Lead-vehicle speed RMSE over 50 Monte Carlo runs. Values are reported as mean $\pm$ standard deviation across the 50 runs.}
    \begin{center}
        \begin{tabular}{|c|c|c|}
            \hline
            \multirow{2}{*}{\textbf{Data Used for RMSE Test}} & \multicolumn{2}{c|}{\textbf{Speed RMSE (m/s)}} \\ \cline{2-3}
             & \textbf{  DKL  } & \textbf{GP} \\ \hline
            Episode 6 & $0.0788 \pm 0.0009$ & $0.1311 \pm 0.0010$  \\ \hline
            Episode 7 & $0.0994 \pm 0.0009$ & $0.1500 \pm 0.0014$ \\ \hline
            Episode 8 & $0.0873 \pm 0.0009$ & $0.2018 \pm 0.0013$ \\ \hline
            Episode 9 & $0.0760 \pm 0.0017$ & $0.2645 \pm 0.0017$ \\ \hline
            Episode 10 & $0.0931 \pm 0.0010$ & $0.1352 \pm 0.0013$ \\ \hline
        \end{tabular}
    \end{center}
    \label{tab1}
\end{table}

\subsection{Cumulative Reward Evaluation}

\begin{figure}[ht!]
  \centering
  \includegraphics[width=1.0\linewidth, height=5.5cm]{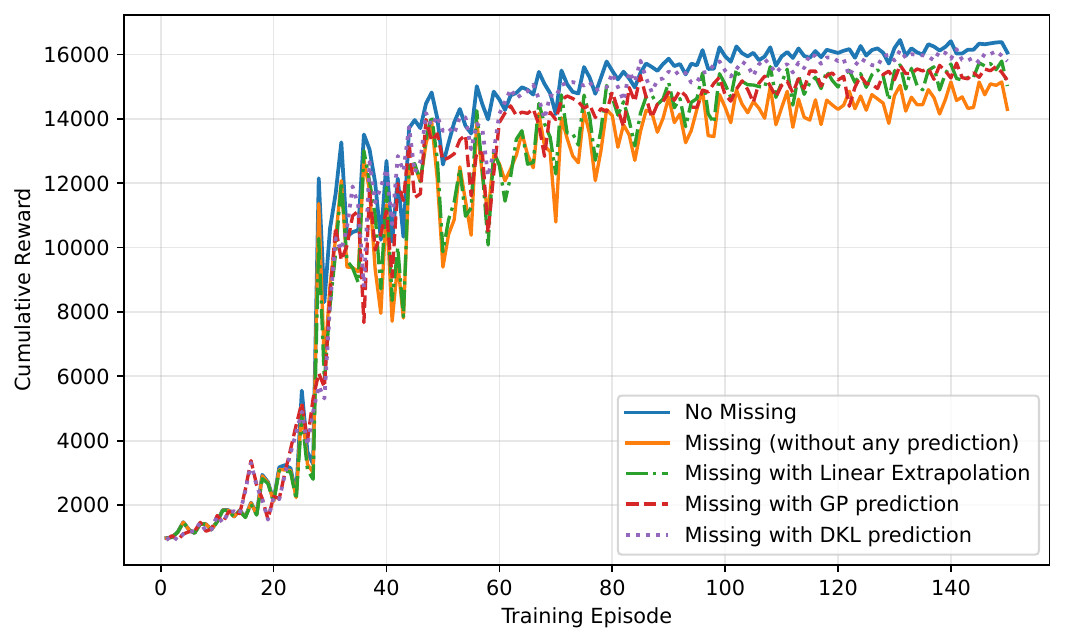}
  \caption{The comparison of the cumulative reward of the PPO algorithm with different predictions over training episodes. The blue line ('No Missing' case) shows the performance of the PPO when the measurements are completely available, while the rest are with burst duration is $36s$. A more detailed comparison can be seen in table~\ref{tab:cumreward_comparison}. The orange line is for the missing case without any prediction, while the green line is with linear extrapolation to predict the missing value.}
  \label{fig:fig4-3}
\end{figure}

\begin{table}[htbp]
    \centering
    \caption{Comparison of the PPO cumulative reward.}
    \label{tab:cumreward_comparison}
    \footnotesize

    \begin{tabularx}{\columnwidth}{X X X X}
        \toprule
        \textbf{Case} &
        \textbf{Burst Duration (s)} &
        \textbf{Cumulative Reward (final episode)} &
        \textbf{Cumulative Reward (mean of last 20)} \\
        \midrule

        No Missing
        & -- 
        & $16062.67$ & $16210.39$ \\
        \midrule

        \multirow{3}{=}{Missing (without prediction)}
        & 24 & $14292.02$ & $14633.99$ \\
        & 36 & $14296.68$ & $14685.91$ \\
        & 48 & $14270.89$ & $14708.29$ \\
        \midrule

        \multirow{3}{=}{Missing with linear extrapolation}
        & 24 & $15512.13$ & $15665.04$ \\
        & 36 & $15021.80$ & $15387.23$ \\
        & 48 & $14278.05$ & $14699.99$ \\
        \midrule

        \multirow{3}{=}{Missing with GP pred. (PPO-GP)}
        & 24 & $15167.42$ & $15383.18$ \\
        & 36 & $15202.55$ & $15454.23$ \\
        & 48 & $15289.25$ & $15524.75$ \\
        \midrule

        \multirow{3}{=}{Missing with DKL pred. (PPO-DKL)}
        & 24 & $15774.53$ & $15948.79$ \\
        & 36 & $15794.80$ & $15958.91$ \\
        & 48 & $15810.39$ & $15971.26$ \\
        
        \bottomrule
    \end{tabularx}
\end{table}

In this experiment, we also compare with linear extrapolation to reconstruct the missing leading vehicle speed data. This method uses $N_{le}=10$ last observations to construct a first-order linear model, $v(t)=a_{le}t+b_{le}$, with $a_{le}$ and $b_{le}$ obtained with least squares. The missing speed is then estimated as $ \hat{v}^{AV}_{k}=a_{le}^{}t_k+b_{le}^{}$. The extrapolated value is not fed back into the history to maintain causality in the prediction and avoid recursive error propagation.

Fig.~\ref{fig:fig4-3} reveals that despite PPO showing a consistent stable trend of the cumulative reward in the final episodes for all tested cases, it can be seen that for the missing cases, utilising DKL prediction generally shows better performance than GP prediction and linear extrapolation. The use of DKL makes the PPO have the cumulative reward closer to the 'No Missing' case. In contrast, the performance of the PPO with the other prediction is closer to the missing case without any prediction system. While the PPO episode increases, the behaviour of the system might shift, making the system become more unpredictable, increasing the nonlinearity and uncertainty of the system. The cumulative reward trend highlights the better prediction that DKL can provide compared to the two remaining methods for the following episodes of the PPO, marking DKL as more reliable for prediction in this case~\cite{singh_deep_2024}.

Another interesting finding is that the linear extrapolation helps the PPO generate a higher cumulative return compared to the PPO-GP with a shorter burst duration ($24s$), although the opposite trend occurs with increasing burst duration as described in table~\ref{tab:cumreward_comparison}. 

We also evaluated the PPO with 50 Monte Carlo runs and set the same burst duration for all cases. Table~\ref{tab:av_speed_comparison} highlights the comparison of the average of the AV speed across the aforementioned cases. Equivalent to the trend of the PPO return, it shows that the average of the AV speed obtained with the trained PPO-DKL is closer to the 'No Missing' case than the one obtained with the trained PPO-GP or one helped with linear extrapolation. Interestingly, the standard deviation of the Monte Carlo runs for PPO-DKL is lower than the one that belongs to PPO-GP, marking the consistency that the former can offer during Monte Carlo runs. 

\begin{table}[htbp]
    \centering
    \caption{Comparison of the average AV speed obtained with different trained PPOs over 50 Monte Carlo runs.}
    \label{tab:av_speed_comparison}
    \footnotesize

    \begin{tabularx}{\columnwidth}{X c c}
        \toprule
        \textbf{Case} &
        \textbf{Burst Duration (s)} &
        \textbf{Average AV Speed (m/s)} \\
        \midrule

        No Missing
        & -- 
        & $8.4760 \pm 0$ \\
        \midrule

        \multirow{3}{=}{Missing (without prediction)}
        & 24 & $7.7614 \pm 0.0011$ \\
        & 36 & $7.7997 \pm 0.0006$ \\
        & 48 & $7.8061 \pm 0.0002$ \\
        \midrule

        \multirow{3}{=}{Missing with Linear Extrapolation}
        & 24 & $8.2490 \pm 0.0006$ \\
        & 36 & $8.1645 \pm 0.0026$ \\
        & 48 & $7.9820 \pm 0.0028$ \\
        \midrule

        \multirow{3}{=}{Missing with GP Prediction (PPO-GP)}
        & 24 & $8.0194 \pm 0.0010$ \\
        & 36 & $8.0556 \pm 0.0013$ \\
        & 48 & $8.0985 \pm 0.0009$ \\
        \midrule

        \multirow{3}{=}{Missing with DKL Prediction (PPO-DKL)}
        & 24 & $8.3059 \pm 0.0003$ \\
        & 36 & $8.3109 \pm 0.0002$ \\
        & 48 & $8.3142 \pm 0.0002$ \\
        
        \bottomrule
    \end{tabularx}
\end{table}

\section{Conclusion}\label{sec:conclusions}
This paper proposes a DKL-based prediction for handling the uncertainty occurring due to missing data during the learning process of a PPO-based mixed-autonomy traffic control. When measurements are missing, the approach considers the predicted uncertainty characterisation before inducing the estimated value into the policy learning. The simulation results indicate that our proposed framework performs better than when GP (PPO-GP) or deterministic linear extrapolation is used. Across different missing-data burst durations, PPO-DKL retained approximately 98\% of the cumulative reward achieved under the 'No Missing' condition.

The proposed framework can effectively handle uncertainty by benefiting from limited samples in the beginning episodes of the policy training. It highlights the ability of DKL in both expressive representation learning and uncertainty estimation. 
Future research directions are on approximation methods within the kernel layer as a means to reduce the algorithm's runtime and involvement of other well-known methods, such as the Kalman filter. 

\bibliographystyle{IEEEtran}
\bibliography{refs}

\vspace{12pt}

\end{document}